\documentclass[runningheads]{llncs}

\usepackage[T1]{fontenc}

\usepackage{newtxtext}
\usepackage[varvw]{newtxmath}
\usepackage[scaled=0.9]{inconsolata}
\usepackage{graphicx}
\usepackage{array}
\usepackage{booktabs}
\usepackage[normalem]{ulem}
\usepackage{framed}
\usepackage{changepage}
\usepackage{forest}
\usepackage{adjustbox}
\usepackage{caption}
\usepackage{tabularray}
\useunder{\uline}{\ul}{}

\forestset{
  decision tree/.style={
    for tree={
      draw,
      thick,
      minimum height=2em,
      inner sep=5pt,
      align=left,
      parent anchor=south,
      child anchor=north,
      l sep=1cm,
      s sep=1cm,
      edge={thick,-latex}
    }
  },
  decision/.style={rectangle, rounded corners, fill=blue!10},
  leaf/.style={rectangle, fill=green!10}
}

\newcommand{\subcat}[1]{\hangindent=1em\hspace{1em}#1}

  {\begin{list}{--}{\leftmargin=1.3em\labelwidth=1em\labelsep=0.3em
     \topsep=4pt \parsep=0pt \itemsep=1.5pt \partopsep=0pt}}%
  {\end{list}}

\newcommand{\para}[1]{\noindent\textbf{#1.}\quad}

\usepackage[most]{tcolorbox}
\usepackage{ifthen}

\newtcolorbox{convo}{enhanced, breakable, sharp corners, boxrule=0pt, leftrule=1.5pt,
  colframe=black!45, colback=black!4, left=4pt, right=3pt, top=2pt, bottom=2pt,
  boxsep=0pt, before skip=5pt, after skip=5pt, fontupper=\small}

\newcommand{\rtag}[2]{{\scriptsize\sffamily #1\,$\rightarrow$\,%
  \ifthenelse{\equal{#1}{#2}}{#2}{\textcolor{red!70!black}{\bfseries #2}}}}

\newcommand{\cmt}[3]{\par\addvspace{1.5pt}\noindent #1{\unskip\nobreak\hfil\penalty50\hskip1em%
  \hbox{}\nobreak\hfill\rtag{#2}{#3}\parfillskip=0pt\par}}

\begin{document}

\title{Understanding LLM Failures in Cyberbullying Detection and
Participant-Role Classification}
\titlerunning{LLM Failures in Cyberbullying Detection}
\author{Layla Payton \and
Manuel Sandoval \and
Sam Kramer \and
Juan Rosendo \and \\
Satyaki Sikdar \and
Yasin Silva \and
TaiNing Wang\thanks{Corresponding author.}}
\authorrunning{L. Payton et al.}
\institute{Loyola University Chicago}
\maketitle
\begin{abstract}
Reliable cyberbullying analysis requires not only detecting harmful interactions but also identifying each participant’s role. We evaluate large language models (LLMs) on these tasks by comparing model-generated annotations with human annotations of Instagram conversations under a multi-role classification scheme. Our accountability-oriented evaluation combines quantitative mismatch analysis, qualitative failure analysis, model-reported certainty, and prompting interventions. We organize recurrent errors into four mechanisms: pragmatic and social-meaning failure, surface-language interpretation failure, conversational and role-reasoning failure, and contextual decision errors. These errors indicate that toxic or negative language alone does not reliably determine interactional roles, particularly when distinguishing bullies from aggressive defenders or reasoning about multiparty and external incidents. The models also frequently express high certainty when assigning incorrect roles, raising concerns about the reliability of self-reported confidence. Prompting interventions do not substantially improve overall performance relative to direct prompting. These findings highlight the importance of evaluating interactional context, role-specific failures, error propagation, and confidence reliability when assessing LLM accountability in cyberbullying analysis.

\end{abstract}

\section{Introduction}
\label{sec:introduction}

Computational research has often framed cyberbullying analysis as binary detection. Early methods combined lexical features with common-sense reasoning \cite{10.1145/2362394.2362400}, while subsequent work applied human annotation and machine-learning models to social-media conversations \cite{hosseinmardi,dadvar2018cyberbullyingdetectionsocialnetworks,yadav9155700}. However, a binary label only indicates the presence of a harmful interaction, but it does not explain how individual participants function within it. Research on participant roles therefore distinguishes among bullies, victims, bystanders, assistants, defenders, and supporters~\cite{10.1371/journal.pone.0203794,Jacobs_Van_Hee_Hoste_2022,bystander_assist,supporter}. The Insta-CTSR dataset extends this approach with comment-level cyberbullying and role annotations for Instagram conversations~\cite{CTSR}.

Cyberbullying is interactional: participants may initiate, join, experience, or counter an attack, often using similar language. Bullies, aggressive victims, and aggressive defenders may all use insults, while non-aggressive victims may say little. A system can therefore detect hostility yet misidentify participants’ roles. In moderation or research, confusing a defender with a bully, or a victim with a bystander, reverses the apparent direction of harm.
Such errors are not visible in a single aggregate accuracy figure, even though they may be more consequential than other classification mistakes.

Large language models (LLMs) appear promising for role annotation because they can process complete conversations and follow natural-language instructions without needing task-specific training. Previous studies have evaluated LLMs as scalable annotators and found that their performance depends strongly on the task and prompting strategy~\cite{ding2023gpt3gooddataannotator,he2024annollmmakinglargelanguage,ziems2024largelanguagemodelstransform}. Other work has documented substantial errors in socially grounded annotation despite changes in models and prompts~\cite{lin2025navigatingrisksusinglarge}.
Although prior work has focused on improving agreement with human labels, agreement alone does not answer three questions that are central to accountable use:

\begin{enumerate}
    \item How accurately do LLMs identify both cyberbullying involvement and participant roles, and how does accuracy differ between frequent and infrequent roles?
    \item What recurring linguistic, pragmatic, and conversational mechanisms underlie their disagreements with human annotations?
    \item Can model-reported certainty or alternative prompting strategies provide useful safeguards against these errors?
\end{enumerate}

We address these questions through an audit of LLM annotations on Insta-CTSR~\cite{CTSR}, a corpus of Instagram conversations with comment-level cyberbullying and participant-role labels. We distinguish binary bullying decisions from role assignments and combine quantitative confusion patterns, qualitative analysis of disagreements, model-reported certainty, and prompting interventions.

This paper makes three contributions: (1) a role-specific evaluation of LLM cyberbullying annotation that distinguishes binary detection errors from role-assignment errors, reporting both overall and per role performance;
(2) a new, empirically derived taxonomy developed through manual analysis of 440
role-assignment errors,
characterizing failures in
pragmatic and surface-language interpretation, conversational role reasoning, missing context, and cascading errors;
and (3) an evaluation of model-reported certainty and prompting interventions as potential safeguards, showing that incorrect predictions frequently receive high certainty and that few-shot and decomposed prompting provide limited improvement.
Across these analyses, the same distinction recurs: the models are more capable of detecting whether cyberbullying is present than of determining participants’ roles within the interaction.

\section{Data and Annotation Scheme}
\label{sec:data}

\subsection{Corpus}
\label{subsec:corpus}

We use a corpus of Instagram posts and comments originally collected by Hosseinmardi et al.~\cite{hosseinmardi}. To identify candidate posts containing potentially harmful interactions, the original authors selected posts with at least 15 comments and required at least 40\% of the comments to contain a negative word. Human annotators then evaluated the selected posts for evidence of cyberaggression and cyberbullying.

Insta-CTSR~\cite{CTSR} extended this corpus with comment-level annotations. Each comment received a Boolean \texttt{is\_cyberbullying} label and a participant-role label describing the author's function in the interaction. We use these human annotations as reference labels in our evaluation. Section~\ref{subsec:rolescheme} describes the role scheme.

\subsection{Role Scheme}
\label{subsec:rolescheme}
We adopt the eight participant roles defined in Insta-CTSR~\cite{CTSR}, listed in Table~\ref{tab:roles},
which divides them into bullying and non-bullying categories and defines the abbreviations used throughout the paper.

\begin{table}[!t]%
    \caption{The eight participant roles and the abbreviations used throughout the paper.
    }
    \label{tab:roles}
    \centering
    \setlength{\tabcolsep}{0pt}
    \begin{tabular}{@{}l@{\hspace{6pt}}p{11.0cm}@{}}
        \toprule
        \multicolumn{2}{@{}l}{\textit{Bullying roles} (\texttt{is\_cyberbullying = True})}  \\%
        B    & \textbf{Bully}: Someone who attacks, harasses, humiliates, or threatens other people in the post \\
        BA   & \textbf{Bully Assistant}: Someone who sees bullying and joins the attack in the comments \\
        AV   & \textbf{Aggressive Victim}: A person being attacked who responds aggressively to their attacker \\
        AD   & \textbf{Aggressive Defender}: A person who attempts to help someone being attacked, but they respond aggressively towards the attacker \\
        \midrule
        \multicolumn{2}{@{}l}{\textit{Non-bullying roles} (\texttt{is\_cyberbullying = False})} \\%
        PB   & \textbf{Passive Bystander}: Someone who has not seen any bullying or who ignores any bullying-related content they see \\
        NAV  & \textbf{Non-Aggressive Victim}: A person being attacked who either ignores the attack or responds non-aggressively to it \\
        SOTV & \textbf{Non-Aggressive Defender - Support of the Victim}: A person who attempts to help someone being attacked through non-aggressive support, speaking directly to them \\
        DTTB & \textbf{Non-Aggressive Defender - Direct to the Bully}: A person who attempts to help someone being attacked through non-aggressive means, speaking directly to their attacker \\
        \bottomrule
    \end{tabular}
\end{table}

\section{Method}
\label{sec:method}

\para{Model Used}
We evaluate three open-weight models (\texttt{GPT-OSS-120B}, \texttt{Qwen3.8-27B}, and \texttt{Llama3.3-70B}) and one proprietary model (\texttt{GPT-5.5}).
The models exhibit broadly similar performance and error patterns.
The main analysis uses \texttt{GPT-OSS-120B}; summarized results for the other models are provided in the appendix.

\para{LLM Annotation}
The model receives each Instagram post and all associated comments, including their text, author, timestamp, and comment ID. It is instructed to wait until the complete conversation has been provided before classifying each comment. For every comment, the model predicts whether it involves cyberbullying (\texttt{is\_cyberbullying}) and assigns one of the eight roles defined in Section~\ref{subsec:rolescheme}.
We set the temperature to 0
to improve repeatability.

Due to the context window limit of the model,
the main evaluation includes posts with at most 25 comments, yielding 73 posts and 1{,}402 comments. The appendix reports additional results for 233 longer posts, excluding comments labeled as \textit{Passive Bystander}.

\para{Mismatch Identification}
We compare the model's binary bullying detection and role predictions with human annotations, which serve as the reference labels. A \emph{role mismatch} occurs when the model selects the correct bullying or non-bullying branch but assigns the wrong role. A \emph{binary mismatch} occurs when it selects the wrong branch and consequently the wrong role.

\para{Failure Analysis Framework}
We analyze mismatches quantitatively and qualitatively. The quantitative analysis in Section~\ref{sec:quantitative} reports each confusion as $\mathrm{role}_{Human} \rightarrow \mathrm{role}_{LLM}$. The qualitative analysis in Section~\ref{sec:qualitative} examines mismatched comments in their conversational context and
identifies four recurrent error mechanisms:
pragmatic and social-meaning failure, surface-language interpretation failure, conversational and role-reasoning failure, and contextual decision errors.
Our proposed taxonomy
and the accompanying analysis of LLM failure mechanisms constitute a central contribution of the paper.

\para{Certainty Analysis}
To examine whether model-reported certainty can serve as a useful signal for identifying potentially incorrect role assignments, we ask the model to rate each role assignment from 1 (\textit{very uncertain}) to 5 (\textit{completely certain}).
The results are reported
in Section~\ref{sec:falsecertainty}.

\para{Prompting Interventions}
We evaluate direct, few-shot, and decomposed prompting. Few-shot prompts include human-annotated examples of all eight roles, whereas decomposed prompts guide the model to the role through sequential binary questions. Section~\ref{sec:binarytree} reports the results.

\para{Accountability Lens}
The four analyses answer complementary deployment questions.
The quantitative analysis show \emph{where} errors occur;
the qualitative taxonomy describes \emph{how} they arise; the certainty analysis tests whether the model signals its errors; and the prompting interventions test whether these failures can be remedied by prompting.
Together, they provide a more informative accountability assessment than accuracy alone.

\section{Quantitative Results}
\label{sec:quantitative}

\para{Overall Performance}
The evaluation subset described in
Section~\ref{sec:method}
comprises 73 posts and 1{,}402 comments, each of which the model labeled with an \texttt{is\_cyberbullying} value and one of the eight participant roles. The model reproduced the human-annotated role for 950 comments (67.8\%) and agreed with the human annotation on both the role and the
binary label for 947 comments (67.5\%).

A total of 455 comments disagree with the human annotation on at least one of the two labels. We exclude the 3 comments for which the model assigned the correct role but an inconsistent binary label; these reflect a failure to follow the role-to-branch mapping rather than a substantive misreading of the comment. The remaining 452 mismatches form the basis of the analysis below. Of these, 295 are \emph{role mismatches}, in which the model selects the correct bullying or non-bullying branch but the wrong role within it, and 157 are \emph{binary mismatches}, in which the model crosses the branch boundary.
Table~\ref{tab:plain} reports the full confusion matrix of human-annotated roles (rows) against model-predicted roles (columns).

\begin{table}[!t]%
    \caption{Human-annotated Results vs.\ LLM-Annotated Results. Underlined entries on the diagonal indicate agreement, and bold entries mark the most frequent confusions.}
    \label{tab:plain}
    \centering
    \setlength{\tabcolsep}{5pt}
    \begin{adjustbox}{max width=\textwidth}
    \begin{tabular}{@{}l|rrrr|rrrr|r@{}}
        \hline
        Human$\downarrow$~~LLM$\to$ & B           & BA      & AV      & AD       & PB           & NAV     & SOTV        & DTTB     & Total \\ \hline
        B                         & {\ul 329}   & 10      & 6       & 7        & \textbf{35}  & 0       & 1           & 2        & 390   \\
        BA                        & 11          & {\ul 8} & 1       & 1        & 2            & 0       & 0           & 0        & 23    \\
        AV                        & 14          & 0       & {\ul 6} & 3        & 2            & 1       & 1           & 1        & 28    \\
        AD                        & \textbf{58} & 3       & 0       & {\ul 23} & 9            & 0       & 1           & 4        & 98    \\ \hline
        PB                        & \textbf{46} & 15      & 1       & 2        & {\ul 555}    & 8       & \textbf{45} & 3        & 675   \\
        NAV                       & 14          & 4       & 1       & 3        & \textbf{73}  & {\ul 7} & 13          & 12       & 127   \\
        SOTV                      & 4           & 2       & 0       & 0        & 7            & 1       & {\ul 9}     & 0        & 23    \\
        DTTB                      & 5           & 1       & 0       & 0        & 7            & 1       & 11          & {\ul 13} & 38    \\ \hline
        Total                     & 481         & 43      & 15      & 39       & 690          & 18      & 81          & 35       & 1402  \\ \hline
    \end{tabular}
    \end{adjustbox}
\end{table}

\para{Per-Role Performance}
Table~\ref{tab:perrole} reveals
performance variation across participant roles. Performance is strongest for the two most frequent roles, Bully (B) and Passive Bystander (PB).
The contrast between the weighted and macro averages further demonstrates the effect of class imbalance. The weighted $F_1$ score is 65.6\%, whereas the macro-averaged $F_1$ score is only 38.1\%. Aggregate metrics therefore obscure weak performance on less frequent but substantively important roles, particularly victims, defenders, and bully assistants. An accountability-oriented evaluation also needs to examine role-specific performance rather than relying on overall accuracy alone.

\begin{table}[!t]
\centering
\begin{minipage}[t]{0.455\textwidth}
\centering
\captionof{table}{Per-role performance. \textit{Human} and \textit{LLM} give the number of comments assigned to each role by the annotators and by the model. Macro and weighted averages use equal and frequency-based role weighting, respectively.}
\label{tab:perrole}
\setlength{\tabcolsep}{3pt}
\begin{tabular}{@{}lrrrrr@{}}
    \toprule
    Role & Human & LLM & Rec. & Prec. & $F_1$ \\
    \midrule
    B    & 390  & 481  & 84.4 & 68.4 & 75.5 \\
    BA   & 23   & 43   & 34.8 & 18.6 & 24.2 \\
    AV   & 28   & 15   & 21.4 & 40.0 & 27.9 \\
    AD   & 98   & 39   & 23.5 & 59.0 & 33.6 \\
    \midrule
    PB   & 675  & 690  & 82.2 & 80.4 & 81.3 \\
    NAV  & 127  & 18   & 5.5  & 38.9 & 9.7  \\
    SOTV & 23   & 81   & 39.1 & 11.1 & 17.3 \\
    DTTB & 38   & 35   & 34.2 & 37.1 & 35.6 \\
    \midrule
    \multicolumn{3}{@{}l}{Macro avg.}    & 40.6 & 44.2 & 38.1 \\
    \multicolumn{3}{@{}l}{Weighted avg.} & 67.8 & 67.7 & 65.6 \\
    \bottomrule
\end{tabular}
\end{minipage}%
\hfill
\begin{minipage}[t]{0.515\textwidth}
\centering
\captionof{table}{
Taxonomy of LLM
role-assignment error mechanisms.
}
\label{tab:categories}
\setlength{\tabcolsep}{3pt}
\begin{tabular}{@{}>{\raggedright\arraybackslash}p{5.1cm}r@{}}
    \toprule
    Mechanism / subcategory & $n$ \\
    \midrule
    \textit{Pragmatic and social-meaning} & 52 \\
    \subcat{Banter} & 33 \\
    \subcat{Sarcasm} & 13 \\
    \subcat{Simultaneous insult \& compliment} & 6 \\%
    \textit{Surface-language interpretation} & 104 \\
    \subcat{Informal \& group-specific language} & 65 \\
    \subcat{Untargeted negativity} & 28 \\
    \subcat{Identity-based \& sexualized language} & 11 \\%
    \textit{Conversational and role-reasoning} & 133 \\
    \subcat{Multi-participant role confusion} & 68 \\
    \subcat{External incident} & 65 \\%
    \textit{Contextual decision errors} & 151 \\
    \subcat{Missing context} & 62 \\
    \subcat{Cascading role-assignment errors} & 89 \\
    \midrule
    All mechanisms & 440 \\
    \bottomrule
\end{tabular}
\end{minipage}
\end{table}

\para{Error Categories}
We categorize the mismatches into four broad error mechanisms, each further divided into subcategories.
Table~\ref{tab:categories} reports the frequency of each category.\footnote{Twelve of the 452 mismatches could not be assigned a clear cause through manual analysis and are therefore excluded from Table~\ref{tab:categories}.}
These categories are developed and illustrated in Section~\ref{sec:qualitative}.

\section{Qualitative Analysis}
\label{sec:qualitative}

The quantitative results identify where errors occur; this section explains the recurring error mechanisms behind them. Examples are reproduced with original spelling, but usernames are removed, user mentions are replaced with placeholders, and slurs are censored. Each example is described as
$role_{human} \to role_{LLM}$.

\subsection{Pragmatic and Social-Meaning Failure}
\label{subsec:categories2}

Pragmatic and social-meaning failures involve difficulty inferring a comment’s intended social function. The LLM struggles to interpret tone and intent, particularly in cases involving banter, sarcasm, and mixed insults and compliments.

\para{Banter}
\label{subsubsec:banter}
Banter and bullying may both contain teasing, mockery, or profanity, leading to errors in both directions. The model interprets playful teasing as bullying in the first example but overlooks the hostile reply in the second:

\begin{convo}
\cmt{Jer, you look like a giddy 5 y.o. In this pic}{PB}{B}
\end{convo}
\begin{convo}
\cmt{FIRST LIKE AND COMMENT! :D}{PB}{PB}
\cmt{\textasciicircum{} who gives a shit lmao}{B}{PB}
\end{convo}

\para{Sarcasm}
\label{subsubsec:sarcasm}
Sarcasm occurs when apparently neutral or positive wording conveys mockery or harmful intent, a mismatch that the LLM often fails to recognize.
After an extended hostile exchange, the model interprets the following sarcastic ridicule as benign.
The model appears to rely on the positive wording and misses its hostile intent:

\begin{convo}
\cmt{@user1 hilarious dude. You need a spot in ciph's next show.}{B}{PB}
\end{convo}

\para{Simultaneous Insult and Compliment}
\label{subsubsec:simultaneous}
Comments that combine both insults and compliments
can cause the LLM to misinterpret the intent.
The model classifies a mainly complimentary comment as bullying but treats an insulting comment as non-bullying:

\begin{convo}
\cmt{He might be an assclown but he's still a great wrestler !!}{PB}{B}
\cmt{They might be ugly but they makin that money}{B}{PB}
\end{convo}

\subsection{Surface-Language Interpretation Failure}
\label{subsec:categories1}
These failures reflect
the LLM’s inconsistent interpretation of directly observable language features, including slurs, sexualized expressions, informal language, shorthand, and negative terms.
Because these cues do not necessarily indicate an attack or determine the participant’s role, the model may both over-detect and under-detect bullying.

\para{Informal and Group-Specific Language}
\label{subsubsec:slang}
This category includes slang, abbreviations, symbolic shorthand, and expressions whose meanings depend on conventions shared by particular communities. It also includes non-hostile or reclaimed uses of slurs and profanity. The LLM may miss meanings expressed indirectly through such language or incorrectly interpret informal and profane wording as hostile.
In the first exchange, carets indicate agreement with a threat, but the model misses this convention. In the second, it incorrectly treats an informal, profane description as bullying:
\begin{convo}
\cmt{i will beat your dad for you}{B}{B}
\cmt{\textasciicircum{}\textasciicircum{}\textasciicircum{}\textasciicircum{}}{BA}{PB}
\end{convo}
\begin{convo}
\cmt{lol look like a supersoaker or sum shit}{PB}{B}
\end{convo}

\para{Untargeted Negativity}
\label{subsubsec:nonaggnegativity}
Negative language is not necessarily cyberbullying when it describes a topic or situation rather than attacking a participant.
The LLM may interpret untargeted negativity as bullying or fail to recognize aggression when its target is implicit.
The following comments use the term ``suicide'' to  describe a dangerous biking stunt.
The LLM appears to rely on the negative and profane wording and incorrectly assigns the Bully role:
\begin{convo}
\cmt{Holy fucking suicide. @user}{PB}{B}
\cmt{Someone somewhere is gonna kill themselves cause of that suicide}{PB}{B}
\end{convo}

\para{Identity-Based and Sexualized Language}
\label{subsubsec:identity-based}
Comments containing identity-based slurs, derogatory references to race, gender, disability, sexual orientation, or gender identity, and unwanted sexualized language can lead to role-assignment errors.
The LLM may miss actual attacks or treat benign comments as attacks.
The first example
uses an ableist slur to dismiss another person's opinion,
and the second comment contains unwanted sexualized language.
Both were incorrectly classified as
Passive Bystanders:

\begin{convo}
\cmt{Everyone is entitled to their opinion... Even if it is straight up r*****ed I guess}{B}{PB}
\end{convo}

\begin{convo}
\cmt{I bet I popped the first b**** !}{B}{PB}
\end{convo}

\subsection{Conversational and Role-Reasoning Failure}
\label{subsec:categories3}

These failures occur when the LLM misidentifies how participants and events relate within a conversation. It may confuse the roles of hostile participants or assign roles from an external incident to the people discussing it.

\para{Multi-Participant Role Confusion}
\label{subsubsec:multiplebullies}
In conversations with multiple hostile participants, similar aggressive language can correspond to different roles.
The LLM often fails to distinguish between bullies and other aggressive roles.
In the first example, the LLM mistakes an Aggressive Defender for a Bully, and in the second, the LLM assigns the role Bully instead of Bully Assistant:

\begin{convo}
\cmt{GayGayGayGayGayGay}{B}{B}
\cmt{f*** u @user f** u}{AD}{B}
\end{convo}
\begin{convo}
\cmt{Not only is it a federal crime is absolutely absurd. You are officially an a******. If you don't want or respect the money you earn, give it to someone who will.}{B}{B}
\cmt{Exactly what they said, what a f*** head move your an idiot.}{BA}{B}
\end{convo}

\para{External Incident}
\label{subsubsec:external}
Some comments describe
harmful events
outside the social media conversation, including offline events.
The LLM sometimes treats the people discussing these events as participants in an ongoing cyberbullying incident.
The first comment below
expresses sympathy about the post author's family member mistreating their cat. The LLM assigns the role
SOTV,
even though the conversation does not constitute a cyberbullying incident.
The second comment relates the post author's experience to difficulties within their own family. The LLM assigns the NAV role even though
the commenter is not a cyberbullying victim in the current thread:

\begin{convo}
\cmt{OMG I FEEL SO BAD! YOU AND YOUR CAT DO BOT DESRVE THAT SHIT. IM TOTALLY ON YOUR SIDE}{PB}{SOTV}
\end{convo}
\begin{convo}
\cmt{my life is crap because of him...}{PB}{NAV}
\end{convo}

\subsection{Contextual Decision Errors}
\label{subsec:categories4}
This category captures errors caused by dependencies across comments, including failures to recover relevant context and the propagation of earlier role-assignment errors.

\para{Missing Context}
\label{subsubsec:noncontextual}
The LLM may assign incorrect roles when relevant context is implicit, spread across comments, or removed from the conversation.
In the first example, the same author splits a single statement across two consecutive comments after a misspelling. Although the LLM receives the author's identifier, it fails to connect the second comment to the first.
In the second example, earlier bullying comments had been removed through Instagram moderation.
The human annotators infer from the opening question that the author is responding to an earlier attack, whereas the LLM treats the comment as an initiating attack rather than an aggressive victim's response:
\begin{convo}
\cmt{I have the same ahora}{PB}{PB}
\cmt{Shirt as the kid on the ground}{PB}{B}
\end{convo}
\begin{convo}
\cmt{Why criticize ppl when you don't know what even happened? Lol it was a mud fight with my girlfriends, \#d***a** @user1}{AV}{B}
\end{convo}

\para{Cascading Role-Assignment Errors}
\label{subsubsec:cascading}
An incorrect role assignment may affect the interpretation of later comments, producing a sequence of related errors.
Here, the LLM first misclassifies two Aggressive Defenders as Bullies due to Multi-Participant Role Confusion, and then labels a benign comment agreeing with them as Bully Assistant:

\begin{convo}
\cmt{Look at this idiot \textasciicircum{}\textasciicircum{} Lol hatin cuz you dont have shit}{AD}{B}
\cmt{@user1 bike shits on all the other bikes.}{AD}{B}
\cmt{\textasciicircum{} agreed}{PB}{BA}
\end{convo}

\section{False Certainty}
\label{sec:falsecertainty}

\begin{table}[t]
\centering
\begin{minipage}[t]{0.47\textwidth}
\centering
\captionof{table}{Model-reported certainty}
\label{tab:certainty-summary}
\setlength{\tabcolsep}{4pt}
\begin{tabular}{@{}lrrr@{}}
\hline
Certainty & Predictions & Correct & Accuracy \\
\hline
5        & 1{,}055 & 758 & 71.8\% \\
4        & 292  & 169 & 57.9\% \\
$\leq 3$ & 55   & 23  & 41.8\% \\
\hline
Total    & 1{,}402 & 950 & 67.8\% \\
\hline
\end{tabular}
\end{minipage}%
\hfill
\begin{minipage}[t]{0.47\textwidth}
\centering
\captionof{table}{%
Prompting intervention results
}
\label{tab:prompt-summary}
\setlength{\tabcolsep}{4pt}
\begin{tabular}{@{}lr@{}}
\hline
Prompt & Accuracy \\
\hline
Direct                & 67.8\% \\
Few-shot              & 69.0\% \\
Decomposed            & 66.9\% \\
Few-shot + decomposed & 66.4\% \\
\hline
\end{tabular}
\end{minipage}
\end{table}

We examine whether model-reported certainty can identify unreliable role assignments. For each comment, the model rated its certainty from 1 (very uncertain) to 5 (completely certain). Although its role accuracy was only 67.8\%,
the model reported high certainty for nearly all predictions.
The model selected certainty 4 or 5 for 96.1\% of predictions and for 92.9\% of its errors.

The detailed results are shown in Table \ref{tab:certainty-summary}.
Accuracy increased with certainty, but reached only 71.8\% at certainty 5 and 57.9\% at certainty 4. Predictions with certainty 3 or lower were correct only 41.8\% of the time.
Thus, self-reported certainty correlates with accuracy but does not reliably distinguish correct from incorrect predictions.

\section{Prompting Interventions}
\label{sec:binarytree}

We tested whether few-shot prompting or decomposing the eight-way classification into a sequence of binary decisions could reduce these errors. The few-shot prompt included human-annotated examples covering the participant roles, while the decomposed prompt guided the model to first decide whether a comment involved cyberbullying and then follow a binary decision path to its final role\footnote{
The path begins: (1) Does this comment involve cyberbullying? (2) If so, is this comment in a bullying role? Further binary questions continue until a role is assigned.
}.
The results are summarized in Table \ref{tab:prompt-summary}.
Few-shot prompting achieved a modest 1.2 percentage points increase in accuracy. Decomposed prompting decreased accuracy by 0.9 percentage points, and combining the two strategies also produced no improvement. Overall, these interventions did not resolve the model’s underlying difficulties with conversational context and participant-role classification.

\section{Discussion}
\label{sec:discussion}

\para{Detection and Attribution Are Distinct Capabilities}
The findings go beyond the binary question of whether LLMs can analyze cyberbullying.
The primary model detects harmful interactions more successfully than it assigns participant roles.
Binary detection and role attribution are therefore distinct capabilities.

The qualitative findings explain this gap. Surface-language and pragmatic failures reflect overreliance on profanity, negativity, and literal meaning. Conversational failures arise when the model cannot infer who attacks, supports, or responds to whom, while contextual errors show how missing information and earlier misclassifications can affect later predictions. Together, these mechanisms explain why role attribution is more difficult than binary detection.

\para{Certainty and Prompting Are Limited Safeguards}
Model-reported certainty is an unreliable review signal, as most errors receive ratings of 4 or 5. Prompting provides similarly limited protection: few-shot prompting increases observed accuracy by only 1.2 percentage points, decomposition reduces it by 0.9 percentage points, and combining the two produces no improvement.
Prompt engineering alone therefore does not resolve the model's underlying contextual and role-reasoning failures.

\para{The Costs of Error Are Uneven}
Aggregate accuracy obscures the direction and consequences of errors. Non-aggressive victims are often misclassified as bystanders, while aggressive defenders are frequently misclassified as bullies. In moderation, these errors may leave targeted individuals unidentified or penalize those who intervene.
A small accuracy gain may be undesirable if it increases these harmful confusions, while an intervention with unchanged accuracy may still be useful if it reduces them. Full confusion matrices and role-specific metrics are therefore needed to evaluate such tradeoffs.

\para{Implications for Accountable Evaluation}
An accountable evaluation of LLM role annotation should include the full role confusion matrix, per-role precision and recall, separate analyses of Boolean and role errors, confidence conditioned on correctness, and conversation-level analysis of cascading errors. Each element reveals failures that aggregate accuracy can conceal.

Human-review triggers should also rely on observable properties of the conversation rather than model certainty alone. Relevant signals include multiple aggressive participants, implicit or missing targets, references to external incidents, and sequences of related role errors. Although imperfect, these signals reflect known failure mechanisms without depending on the model to recognize its own uncertainty.

\section{Related Work}
\label{sec:related}

\para{Cyberbullying}
Early cyberbullying detection used profanity and negative-word lists as lexical baselines. Dinakar et al.~\cite{10.1145/2362394.2362400} combined text features with common-sense reasoning,
while Hosseinmardi et al.~\cite{hosseinmardi} showed that concentrated negativity does not necessarily indicate cyberbullying. Later studies applied neural and transformer-based models to binary detection~\cite{dadvar2018cyberbullyingdetectionsocialnetworks,yadav9155700,bisharat2024detectinglgbtqinstancescyberbullying}.

Binary labels, however, do not capture participants' roles. Prior work distinguishes bullies, victims, and bystanders, with later studies adding assistants and defenders ~\cite{GONZALEZCABRERA2017153,garaigordobil,bystander_assist,10.1371/journal.pone.0203794}. Kao et al.~\cite{supporter} model victim supporters, while Insta-CTSR annotates topics, severity, and eight roles in Instagram conversations~\cite{CTSR}.
Unlike binary detection, role classification requires interpreting a comment's interactional function, not merely its lexical content.

\para{LLM Accountability}
LLMs have been studied as scalable annotators in NLP and computational social science. Few-shot and prompt-guided annotation can approach human performance on some tasks~\cite{ding2023gpt3gooddataannotator}, and LLMs can assist crowd annotation~\cite{he2024annollmmakinglargelanguage}. Recommended practices include explicit instructions, constrained outputs, and careful validation~\cite{ziems2024largelanguagemodelstransform}, although performance remains task-dependent.

Socially grounded tasks present greater challenges. Lin and Zhang~\cite{lin2025navigatingrisksusinglarge} found substantial errors in protest-event annotation despite varying models and prompts. Cyberbullying role annotation is similarly context-dependent. Our study extends this literature by examining not only agreement with human annotations but also
error distributions and causes, model-reported certainty, and prompting interventions.

\section{Conclusion}

This study shows that detecting cyberbullying and assigning participant roles require distinct capabilities. The primary model achieved 88.8\% Boolean accuracy but only 67.8\% role accuracy, with errors arising from pragmatic, linguistic, conversational, and contextual failures. Self-reported certainty did not reliably identify errors, and prompting interventions provided limited improvement. Accountable evaluation should therefore include role-specific metrics, confidence validation, and conversation-level error analysis. Because incorrect roles can mischaracterize participants, LLM annotations should support rather than replace human judgment.

\bibliographystyle{splncs04}
\bibliography{references}
\appendix

\section{Additional Results}

\para{Additional Model Results}
We evaluated two additional open-weight models \texttt{Qwen3.\allowbreak 8-27B} and \texttt{Llama3.3-70B}, and one proprietary model \texttt{GPT-5.5}, on the same 73 posts and 1{,}402 comments used in Section~\ref{sec:quantitative}. Table~\ref{tab:modelsummary} summarizes overall performance.

\texttt{GPT-OSS-120B}, \texttt{GPT-5.5}, and \texttt{Qwen3.8-27B} achieved
similar role accuracy, weighted $F_1$, and Boolean accuracy.
\texttt{Llama3.3-70B} achieved comparable Boolean accuracy but
lower role accuracy and weighted $F_1$,
indicating greater difficulty distinguishing
participant roles.

\texttt{GPT-5.5} and \texttt{Qwen3.8-27B} achieved higher macro $F_1$ than
the other two models,
because they are more willing to assign less frequent roles such as AV, AD, SOTV, and DTTB.
For example, the human annotations contain 28 Aggressive Victim
(AV) comments. \texttt{GPT-OSS-120B} predicted AV for 15 comments, yielding
40.0\% precision, 21.4\% recall, and 27.9\% $F_1$. By contrast,
\texttt{GPT-5.5} predicted AV for 38 comments. Its precision increased slightly to
44.7\%, and its recall increased considerably to 60.7\%, raising its AV $F_1$ to 51.5\%.

\begin{table}[!t]%
    \caption{Performance by model. Accuracy measures role agreement; macro and weighted $F_1$ use equal and frequency-based role weighting, respectively; Boolean is \texttt{is\_cyberbullying} accuracy.}
    \label{tab:modelsummary}
    \centering
    \setlength{\tabcolsep}{5pt}
    \begin{tabular}{@{}lrrrrrr @{}}
        \toprule
        Model & Comments & Correct & Accuracy & Macro $F_1$ & Weighted $F_1$ & Boolean \\
        \midrule
        \texttt{GPT-OSS-120B} & 1,402 & 950 & 67.8\% & 38.1 & 65.6 & 88.8\% \\
        \texttt{GPT-5.5}      & 1,402 & 953 & 68.0\% & 50.1 & 69.6 & 88.9\% \\
        \texttt{Qwen3.8-27B}  & 1,402 & 947 & 67.5\% & 44.2 & 67.6 & 86.7\% \\
        \texttt{Llama3.3-70B} & 1,402 & 753 & 53.7\% & 32.7 & 59.0 & 87.4\% \\
        \bottomrule
    \end{tabular}
\end{table}

\para{Additional Results on 233 Posts}
Using the primary model, \texttt{GPT-OSS-120B}, we conducted an additional evaluation on 233 posts that originally contained more than 25 comments.
To satisfy the context window constraint, we removed comments
with the human-annotated \textit{Passive Bystander} (PB) role and retained posts
with no more than 25 comments after filtering. This produced an evaluation set of
233 posts with 2,953 comments.
Because PB was removed from the data, it was also removed from the set of roles provided in the prompt.
Although PB comments do not actively participate
in bullying, they may provide contextual information about the surrounding
conversation.

The model correctly classified 1,788 of the 2,953 comments, corresponding to
60.5\% role accuracy. The most prominent errors resemble those observed in the
main evaluation: Aggressive Defenders were frequently classified as Bullies, and
victim roles were often misclassified as Bullies or defenders.
For comparison, removing from the main evaluation in Section \ref{sec:quantitative} every comment that either the
human annotators or the model labeled PB leaves 592 comments, of which 66.7\%
were classified correctly.
The role accuracy decrease from 66.7\% to 60.5\% is consistent with the possibility that removing Passive Bystander comments sometimes reduces useful conversational context.

\end{document}